# Putting Out-of-Distribution Detection into Clinical Practice: Safeguarding AD*F*ICE_IT Fall Risk Predictions for Underrepresented Patients

Mohammad Azizmalayeri [1,2]; Bob van de Loo [3,4,5]; Dietrich Rothenbacher [6]; Dhayana Dallmeier [7,8,9]; Marielle Emmelot-Vonk [10]; Natasja M. van Schoor [3,4]; Nathalie van der Velde [3,5]; Ameen Abu-Hanna [1,2]; Giovanni Cinà [1,2]

[1]Medical Informatics Department, Amsterdam UMC location University of Amsterdam, Amsterdam, The Netherlands

[2]Methodology, Amsterdam Public Health Research Institute, Amsterdam, The Netherlands

[3]Aging and Later Life, Amsterdam Public Health Research Institute, Amsterdam, The Netherlands

[4]Department of Epidemiology and Data Science, Amsterdam UMC location Vrije Universiteit Amsterdam, Amsterdam, The Netherlands

[5]Department of Internal Medicine, Section of Geriatric Medicine, Amsterdam UMC location University of Amsterdam, Amsterdam, The Netherlands

[6]Institute of Epidemiology and Medical Biometry, Ulm University, Ulm, Germany

[7]Institute for Geriatric Research, Ulm University Medical Center, Ulm, Germany

[8]Department of Research on Ageing, Agaplesion Bethesda Clinic Ulm, Ulm, Germany

[9]Department of Epidemiology, Boston University School of Public Health, Boston, USA

[10]Department of Geriatrics, University Medical Center Utrecht, Utrecht, The Netherlands

Corresponding author: Mohammad Azizmalayeri, m.azizmalayeri@amsterdamumc.nl

## Abstract

**Purpose:** To demonstrate how out-of-distribution (OOD) detection can be used in clinical practice to identify patients who differ from those represented in the development of the AD*F*ICE_IT fall prediction model and for whom the model may provide unreliable predictions, thereby supporting safer clinical decision-making.

**Methods:** The AD*F*ICE_IT model was originally developed using data from community-dwelling older adults and implemented in a clinical decision support system currently being evaluated in an ongoing clinical trial. We applied an autoencoder-based OOD detection approach to a prospectively collected external dataset of geriatric outpatients to identify patients whose characteristics differed from those of the model's development population. We then compared model discrimination, calibration, and prediction error between patients identified as underrepresented and the remaining patients. We also examined the patient characteristics associated with underrepresentation to better understand which patients may be flagged by this approach.

**Results:** The model's ability to distinguish between patients who did and did not experience a fall was lower among underrepresented patients (AUC 0.55, 95% CI 0.51–0.58) than among the remaining patients (AUC 0.64, 95% CI 0.62–0.66), with poorer calibration. Prediction error increased as patients differed more from the model's development population, with the Brier score increasing from 0.18 (95% CI 0.15–0.22) to 0.26 (95% CI 0.23–0.30). Underrepresentation was associated with several patient characteristics, including incontinence medication and antiepileptic drug use, highlighting the diverse clinical profiles of these patients.

**Conclusion:** This clinical application demonstrates how OOD detection can help identify patients who differ substantially from the population used to develop a clinical prediction model and for whom its predictions may be less reliable. By identifying these patients and highlighting the characteristics that distinguish them, OOD detection could provide an additional safeguard in clinical practice. This would allow clinicians to interpret predictions with greater caution and consider additional assessment when needed.

**Keywords:** Fall prediction, Validation, Underrepresented data, Prediction error

## 1. Introduction

Falls are a major cause of injury, hospitalization, and loss of independence among older adults. Nearly one-third of community-dwelling adults aged 65 years and older, and almost half of those aged over 80 years, experience a fall each year [1]. The consequences can be severe, including fractures, long-term disability, and reduced mobility. Early identification of individuals at increased risk of falling is therefore an important part of fall prevention, allowing healthcare professionals to provide targeted interventions and potentially prevent adverse outcomes [2, 3].

Clinical prediction models have increasingly been developed to support the identification of older adults at risk of falling [4, 5]. These models are typically developed using data from community-dwelling older adults and incorporate established risk factors such as previous falls, use of walking aids, and Parkinson’s disease [6]. Several models have also been externally validated in populations that differ from those used for their development, including geriatric outpatient populations [7, 8]. However, the performance of a prediction model in a new patient population does not necessarily guarantee reliable predictions for every individual patient within that population [9, 10].

This limitation is particularly important in geriatric care, where patients often differ considerably in their health conditions, functional status, medication use, and mobility. Some patients may have characteristics that were uncommon or absent in the data used to develop a prediction model. Consequently, predictions for these patients may be less reliable. For instance, a recent study suggests that models developed in relatively homogeneous populations may perform poorly when applied to more heterogeneous or clinically complex patient groups [11]. In clinical practice, this can have important consequences: underestimating fall risk may result in missed preventive interventions, whereas overestimating risk may lead to unnecessary interventions and healthcare utilization.

Efforts to address differences between development and clinical populations have largely focused on improving the generalization of prediction models through approaches such as recalibration, model updating, and the inclusion of larger and more diverse development datasets [12, 13]. Although these strategies can improve model generalizability, they may not fully address the challenges posed by the considerable heterogeneity of clinical populations. Some patient characteristics will inevitably remain sparsely represented or absent in development data, making it difficult to ensure reliable predictions for all patients [14, 15]. An additional approach is therefore needed: rather than focusing exclusively on improving the prediction model, healthcare professionals should also be able to recognize when a patient differs substantially from the population for which the model was developed. This information could help identify situations in which predictions should be interpreted with caution and additional clinical assessment may be warranted.

Out-of-distribution (OOD) detection offers a potential way to address this challenge. OOD detection identifies individuals whose characteristics differ substantially from those represented in the data used to develop a prediction model [16-18]. By indicating how closely an individual patient resembles the model's development population, OOD detection can help identify patients for whom predictions may be less reliable. Despite the availability of various OOD detection approaches, their practical application in clinical prediction settings remains relatively unexplored. In particular, it remains unclear whether identifying patients who differ from the development population can help recognize those for whom predictions are less reliable, and how this information can be translated into clinically useful insights. Demonstrating the practical value of OOD detection in real-world clinical applications is therefore an important step towards its integration into clinical prediction workflows.

In this study, we demonstrate the practical application of OOD detection to safeguard fall risk prediction in geriatric care, using the AD*F*ICE_IT fall prediction model as a clinical example. AD*F*ICE_IT was developed using multicenter data from community-dwelling older adults and subsequently externally validated in geriatric outpatients. The model has also been implemented in a clinical decision support system (CDSS) currently being evaluated in an ongoing clinical trial, making the reliability of its predictions particularly relevant to clinical practice. Using a prospectively collected external dataset of geriatric outpatients, we applied an autoencoder-based OOD detection approach to identify patients whose characteristics were uncommon or absent in the model development data. Through this clinical application, we aim to illustrate how OOD detection can help identify patients for whom predictions may be less reliable and provide an additional safeguard to support safer use of clinical prediction models.

## 2. Method

### Study Design, Data Source, and Setting

The AD*F*ICE_IT fall prediction models are logistic regression models developed using data from these European cohorts: two Dutch cohorts (the Longitudinal Aging Study Amsterdam [LASA] and B-PROOF) and one German cohort (Activity and Function in the Elderly in Ulm [ActiFE Ulm]). All three cohorts included community-dwelling adults aged 65 years and older. The models were developed to predict the occurrence of any fall or recurrent falls over a 1-year period [19]. Together, these cohorts constitute the development cohort.

The models were subsequently externally validated in a separate population of geriatric outpatients from two multicenter studies: the IMPROveFALL study and the Utrecht Cardiovascular Cohort [20].

In the present study, we focused on AD*F*ICE_IT model for predicting any fall, as this model has been implemented in a clinical decision support system currently being evaluated in an ongoing trial [21]. We used the external validation population to examine whether out-of-distribution (OOD) detection could identify patients for whom the model's predictions may be less reliable.

We considered two evaluation scenarios. In the primary scenario, the model was applied to the external validation population without recalibration or modification. This reflects the situation in which a previously developed prediction model is applied to a new patient population without further adjustment. This scenario allowed us to examine the relationship between patient underrepresentation and predictive performance.

In the second scenario, the model was recalibrated using the external validation population and evaluated again in the same population. This additional analysis allowed us to explore whether recalibration could mitigate the differences in predictive performance between underrepresented and other patients. Unless otherwise stated, all results refer to the primary scenario, with findings from the recalibrated scenario presented separately for comparison. Data processing followed the approach used in the original external validation study [20]; further details are provided in Appendix A.

## Identifying Underrepresented Patients Using OOD Detection

To identify patients whose characteristics differed from those represented in the model development population, we used an autoencoder, an unsupervised machine learning approach that learns patterns in the development data [22, 23]. The autoencoder was trained to reproduce the characteristics of patients in the development population. Patients with characteristics that differed more substantially from those observed during development were generally more difficult for the autoencoder to reproduce and therefore received higher deviation scores. Previous benchmarks using medical tabular datasets have demonstrated the usefulness of this approach for identifying patients who differ from the development data [24, 25].

Throughout this study, we refer to this measure as the “deviation score”, also known as the “out-of-distribution (OOD) score”. Higher scores indicate that a patient's characteristics differ more substantially from those represented in the model development population. Further details on the autoencoder and the computation of deviation scores are provided in Appendix B.

To identify underrepresented patients in the external validation population, we applied a threshold to the deviation scores. Patients with scores above this threshold were classified as underrepresented, while the remaining patients were classified as the comparison group. The threshold determines how strictly patients are classified as underrepresented. In addition to this classification, we examined model performance across the full range of deviation scores to assess whether predictive performance deteriorated progressively as patients differed more from the development population, without relying solely on a specific threshold.

## Model Performance

We evaluated whether the ADFICE_IT model performed differently in patients identified as underrepresented compared with the remaining patients. Model performance was assessed in terms of discrimination and calibration. Discrimination was measured using the area under the receiver operating characteristic curve (AUC), which indicates how well the model distinguishes between patients who experienced a fall and those who did not. Calibration was assessed by examining the agreement between predicted and observed fall risks.

In addition, to examine how prediction reliability changed as patients differed increasingly from the model development population, we divided patients into ten equally sized groups (deciles) based on their deviation scores. For each group, we calculated the Brier score, which measures prediction error by comparing predicted probabilities with observed outcomes. Higher Brier scores indicate greater prediction error. This analysis allowed us to assess whether prediction error increased progressively with greater deviation from the development population and to explore how these findings could inform the selection of a threshold for identifying underrepresented patients in clinical practice.

## Understanding Underrepresented Patients

To better understand why individual patients were identified as underrepresented, we examined which patient characteristics contributed most to their deviation scores, either individually or in combination with other characteristics. To do this, we quantified the contribution of each characteristic to the deviation score using properties of the autoencoder (see Appendix B for further details) [26].

This analysis allowed us to identify the characteristics that contributed most to each patient's deviation score. This is particularly valuable in a clinical setting for two reasons. First, rather than providing only a black-box alert, it offers interpretable information about the patient characteristics associated with deviation from the development data, thereby making the results more actionable and clinically meaningful. Second, the characteristics contributing to deviation may differ between patients, meaning that the clinical implications and appropriate responses may also vary between individuals (see Appendix C for an example).

In addition, we averaged the contributions of individual characteristics across patients to estimate their overall contribution to the deviation from the development data. This analysis can help identify characteristics that are poorly represented in the development population and may therefore point to potential blind spots in the model's application.

We also examined whether the characteristics contributing most to underrepresentation were also important predictors of fall. To do this, we used linear SHAP (SHapley Additive exPlanations) values, which are suited to the linear structure of the logistic regression model and quantify the contribution each characteristic to an individual patient’s fall risk prediction [27]. We averaged these contributions across patients to estimate the overall importance of each characteristic for fall prediction.

Finally, we examined how individual patient characteristics varied across levels of deviation from the development data. This allowed us to identify patterns in the characteristics of patients who were more or less similar to the population used to develop the model.

## Ethical statement

The present study was conducted in accordance with the principles of the Declaration of Helsinki. The study protocols for the participating cohorts were reviewed and approved by the relevant Institutional Review Boards/Medical Research Ethics Committees of the participating institutions, including the Medical Ethics Committee of the VU University Medical Center (Amsterdam) for the Longitudinal Aging Study Amsterdam (LASA), the Medical Ethics Committee of Wageningen University and the Medical Ethics Committees of VU University Medical Center and Erasmus Medical Center for the B-vitamins for the Prevention of Osteoporotic Fractures (B-PROOF) study, the Ethics Committee of Ulm University for the Activity and Function in the Elderly in Ulm (ActiFE Ulm) study, and the Medical Research Ethics Committees of the participating hospitals for the IMPROveFALL study. For the Utrecht Cardiovascular Cohort, the Medical Ethics Committee of the University Medical Center Utrecht reviewed the study. Approval was granted by the respective ethics committees for the use of the cohort data for research purposes.

For all participating cohorts, written informed consent was obtained from the participants before inclusion in the respective studies, with the exception of the Utrecht Cardiovascular Cohort. The Utrecht Cardiovascular Cohort was deemed to not fall within the scope of the Dutch Medical Research Involving Human Subjects Act (WMO), as the study was conducted as part of usual care and did not involve an infringement of the participants' physical and/or psychological integrity. Consequently, formal informed consent was not required for the use of these data under the applicable regulatory framework.

The authors received and had access only to pseudonymized individual-level data. Direct identifiers, including names, addresses, and contact details, had been removed before the data were made available to the research team. No attempt was made to re-identify any participant during or after the study.

## 3. Results

### Baseline Characteristics

The AD*F*ICE_IT development cohort included 5722 participants, while the validation cohort included 1125 patients in total. The characteristics of both cohorts have been reported previously [20]. Table S1 in Appendix A lists all predictors included in the model, highlighting key factors such as fall history and gait speed.

### Underrepresented Patients Analysis

Figure 1(a) shows the distribution of out-of-distribution (OOD) scores, also referred to as deviation scores, in the validation cohort. The median deviation score was 1.14, with an interquartile range of [0.83, 1.59]. We defined patients with deviation scores above the 90th percentile (2.47) as underrepresented, indicating that their characteristics differed more substantially from those represented in the development cohort. Further justification for this threshold is provided in Appendix D. This resulted in the identification of 113 (10.0%) patients as underrepresented.

The AUC of fall prediction was 0.55 (95% confidence interval [CI] 0.51-0.58) in the underrepresented group, compared with 0.64 (95% CI 0.62-0.66) in the remaining patients. This indicates limited discrimination among underrepresented patients, suggesting that the model had difficulty distinguishing between patients who experienced a fall and those who did not in this group.

Figure 1(b) compares the calibration curve for the underrepresented group and the remaining patients. Both groups showed evidence of miscalibration. However, majority of the underrepresented group had high predicted probabilities (e.g., 77% had predicted probabilities greater than 0.55). In this range, the underrepresented group appeared to show more pronounced miscalibration than the remaining patients. A comparison with the calibration curves from the development dataset is provided in Appendix E, further illustrating the more pronounced miscalibration among the underrepresented group.

Figure 1(c) shows the Brier scores for fall prediction across increasing deviation scores. The Brier score increased from 0.18 (95% CI 0.15-0.22) to 0.26 (95% CI 0.23-0.30) as deviation score increased, indicating that greater deviation from the development data was associated with higher prediction error.

Figure 1(d) shows the average predicted and observed fall risk across increasing levels of deviation. Both observed and predicted fall risks increased among patients with higher deviation scores. This pattern suggests that patients with greater deviation also differed in their underlying fall risk from the population represented in the development data.

Taken together, these findings indicate that greater deviation from the development population was associated with poorer discrimination, more pronounced calibration problems, and higher prediction error.

We additionally examined the impact of model recalibration on these findings (see Appendix F). Recalibrating the model in the validation cohort improved overall calibration; however, notable underestimation and overestimation of fall risk persisted among underrepresented patients, which could potentially lead to inappropriate under- or overtreatment. Importantly, because recalibration and evaluation were performed in the same validation cohort, this improvement is specific to that cohort and may not generalize to new patients.

The numerical values underlying the fall risk estimates and prediction errors shown in Figure 1 are provided in Appendix G to facilitate further investigation. We also examined an alternative binning scheme to deciles (Appendix H) and assessed the impact of underrepresented patients on recurrent fall prediction (Appendix I); the findings were consistent with those presented here. We also considered DeepSVDD [28] as an alternative to the autoencoder for calculating OOD scores (Appendix J).

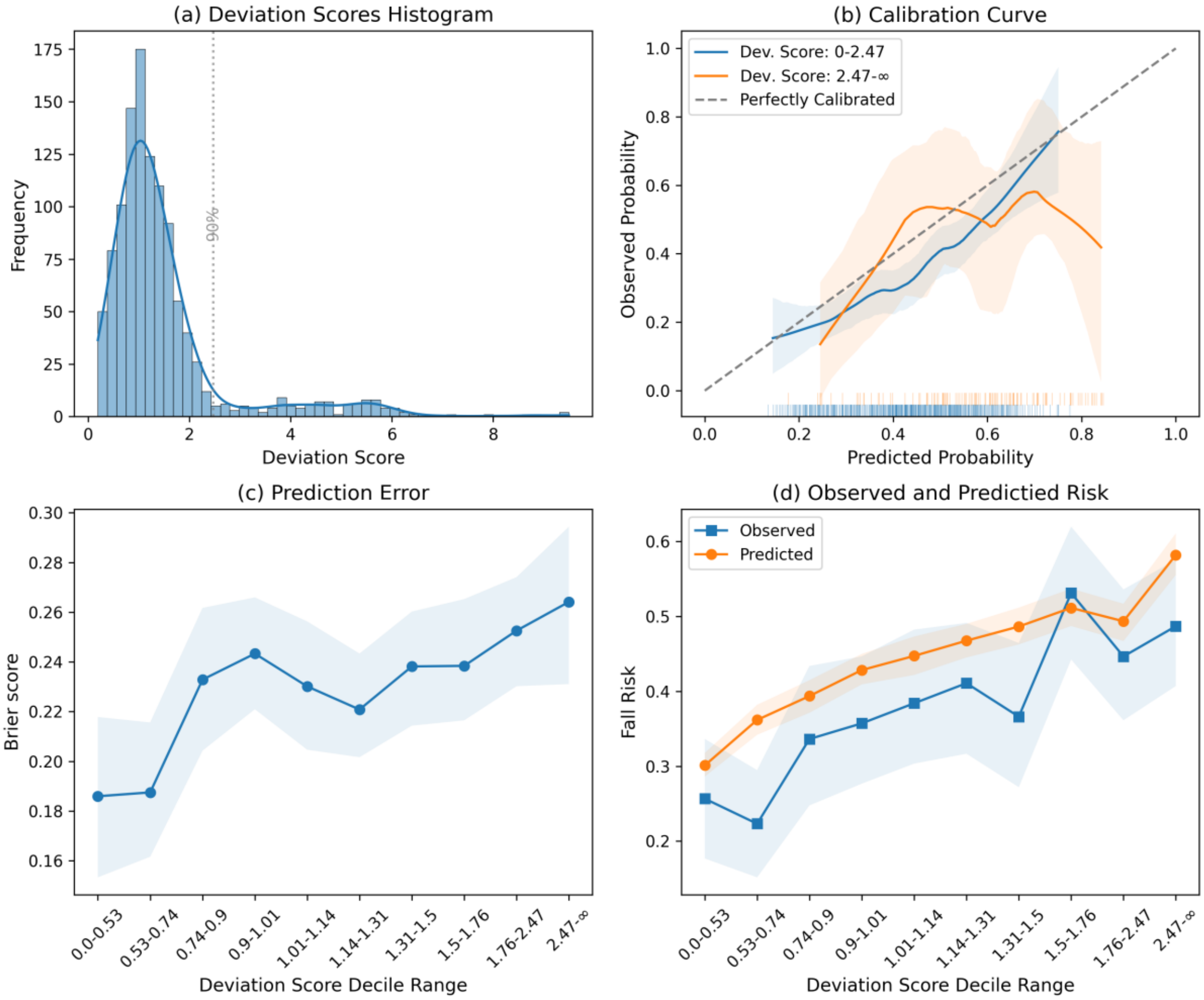

*Figure 1. (a) Distribution of deviation scores in the validation cohort. The dashed line indicates the 90th percentile threshold (2.47), above which patients were classified as underrepresented. Higher scores indicate greater deviation from the development data. (b) Calibration curves for fall prediction among patients with deviation scores below and above the threshold of 2.47. Tick marks along the x-axis show the distribution of predicted probabilities. (c) Fall prediction error, measured by the Brier score, across deciles of deviation scores. (d) Observed and predicted fall risks across deciles of deviation scores. Shaded areas in all panels represent 95% confidence intervals estimated using bootstrapping.*

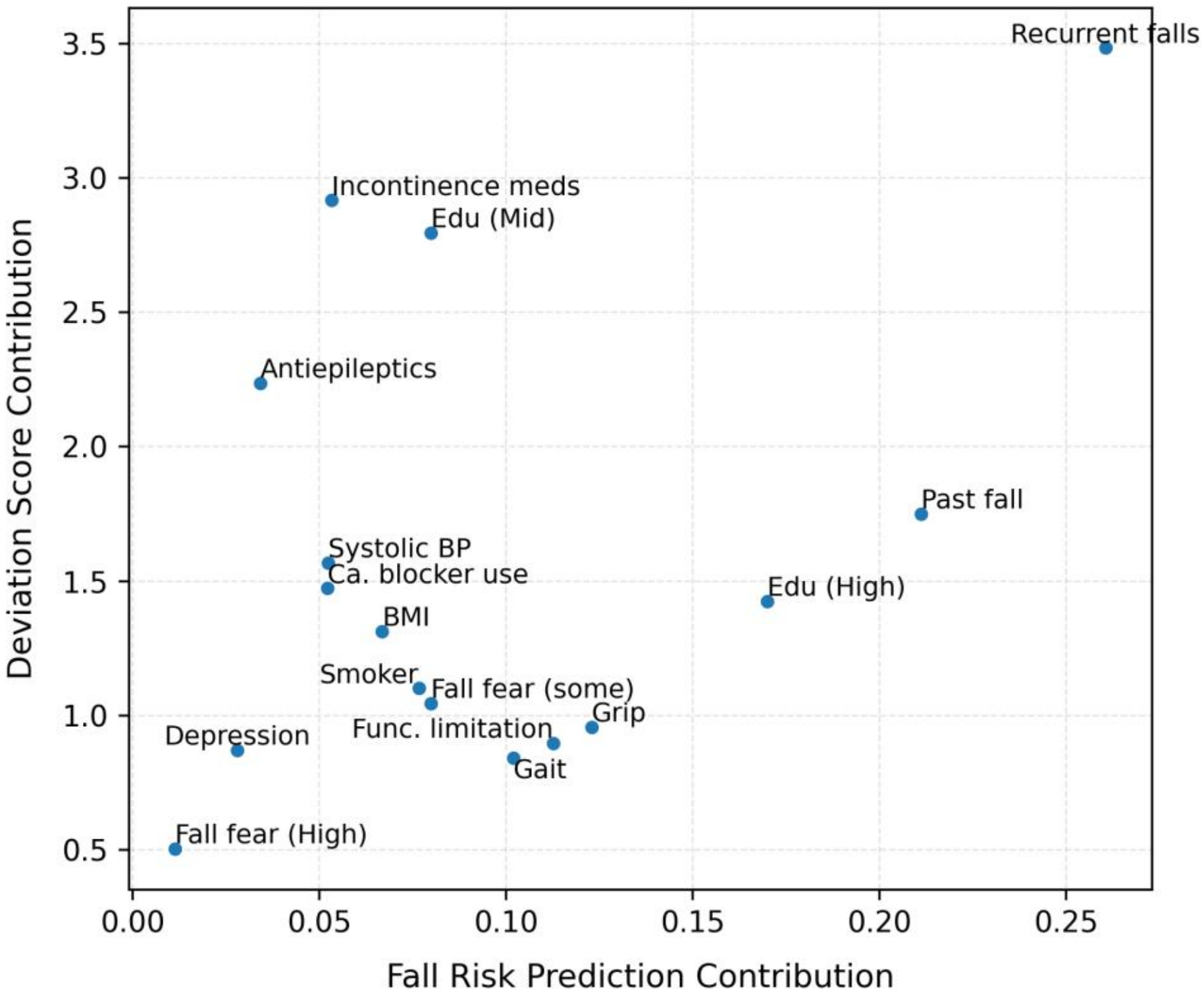

*Figure 2. Scatter plot showing the average contribution of each patient characteristic to the deviation score (y-axis) and to fall risk prediction (x-axis), with the latter quantified using SHAP values.*

## Insights into Underrepresented Patients

We identified the patient characteristics that contributed most to each individual’s deviation score, with a summary provided in Appendix K. These characteristics often had values that were rare or sparsely represented in the development cohort, consistent with elevated deviation scores. For example, only 1% of patients in the development cohort used incontinence medication. Consequently, patients with this characteristic had a feature value that was rarely observed during model development, which could contribute to a higher deviation score.

Figure 2 shows the average contribution of each patient characteristic to deviation from the development data alongside its contribution to fall risk prediction. Characteristics in the upper-right region of the plot are of particular interest, as they contribute substantially to patient deviation while also having a strong influence on fall risk predictions. A history of recurrent falls is a prominent example, showing both a high deviation score with a high SHAP contribution to fall risk prediction. Characteristics in the upper-left region, such as use of incontinence medication, are also of interest. These characteristics contribute substantially to patient deviation but have a relatively limited influence on fall risk prediction. This information could help prioritize characteristics for further investigation, data collection, or model updating.

Figure 2 also shows that deviation from the development data is associated with a range of patient characteristics rather than a single dominant factor, highlighting the heterogeneous nature of the underrepresented group. The largest contributions to deviation were observed for use of incontinence medication, use of antiepileptics, and a history of recurrent falls. These characteristics were also uncommon in the development data: 1% of participants used incontinence medication, 2% used antiepileptic medication, and 11% had a history of recurrent falls. The distribution of patient characteristics across deviation score levels is presented in Appendix L, showing that these characteristics were more frequent among underrepresented patients.

## 4. Discussion

In this study, we demonstrate how out-of-distribution (OOD) detection can be applied in a clinical prediction setting to identify patients who differ substantially from the population used to develop a prediction model and for whom its predictions may be less reliable. Using an autoencoder-based approach, we quantified patient-level deviation from the development data and examined its relationship with the performance of the ADFICE_IT fall prediction model. The model is implemented in a clinical decision support system (CDSS) currently being evaluated in an ongoing clinical trial, providing a clinically relevant example of how OOD detection could be incorporated into an existing prediction workflow. We found that greater deviation from the development data was associated with poorer discrimination, increased prediction error, and worse calibration. In particular, patients identified as underrepresented had lower discrimination and more pronounced calibration problems than the remaining patients. These findings illustrate that even externally validated models, such as ADFICE_IT, may provide less reliable predictions for individual patients whose characteristics differ substantially from those represented in the development data. Importantly, our study goes one step further by demonstrating how these patients can be identified at the individual level, rather than only recognizing performance differences at the group level.

These findings are clinically relevant because unreliable predictions may influence decisions about patient care. Underestimation of fall risk could result in missed opportunities for preventive interventions, whereas overestimation could lead to unnecessary interventions and healthcare utilization, potentially affecting patients' autonomy and confidence. As prediction models become increasingly integrated into clinical workflows, it is important to recognize that adequate average performance does not necessarily guarantee reliable predictions for every patient. Identifying patients for whom predictions may be less reliable is therefore an important consideration for the safe use of clinical prediction models.

Our findings are consistent with the broader understanding that clinical prediction models are often setting- and population-specific and are generally recommended for use within the context in which they were developed [29]. However, differences between development and deployment populations are inevitable in clinical practice due to variation in patient characteristics, referral patterns, healthcare systems, and changes in clinical care over time. Consequently, patients who differ from the development population should be expected in routine clinical use. Restricting model use to narrowly defined populations would limit the potential utility of prediction models. Instead, complementary approaches are needed to help identify situations in which predictions may be less reliable, allowing clinicians to use model-based decision support while remaining aware of its limitations.

This study provides a practical example of how OOD detection could support this process, as illustrated in Figure 3. By calculating a deviation score for each patient, the approach can flag individuals whose characteristics differ substantially from those represented in the development data. Such a flag does not indicate that a prediction is necessarily incorrect, nor does it replace clinical judgment. Rather, it provides an additional signal that a prediction should be interpreted with caution. In these cases, clinicians could review the patient's characteristics, verify relevant input data, consider additional assessment, or place greater emphasis on their clinical judgment and other available information. This approach could allow clinicians to use model predictions while recognizing cases in which additional consideration may be warranted. Such safeguards may be particularly relevant in geriatric care, where multimorbidity, polypharmacy, and functional impairments contribute to patient complexity.

Our analysis also showed that underrepresented patients form a heterogeneous group, with different patient characteristics contributing to their deviation from the development data. This highlights the importance of understanding not only which patients are identified by OOD detection, but also which characteristics contribute to their deviation. For example, we found that incontinence medication use, antiepileptic medication use, and functional limitations were more common among patients with higher deviation scores. Combining this information with the contribution of individual characteristics to fall risk prediction provides further insight into which characteristics are both poorly represented in the development data and relevant to the prediction. This information could help identify potential gaps in the development population and guide decisions about future data collection and model refinement. Furthermore, although recalibration improved overall calibration, miscalibration persisted among underrepresented patients. This suggests that recalibration alone may not fully address the challenges associated with patients whose characteristics differ substantially from those represented in the development data.

Beyond the application demonstrated here, our findings suggest that developers and implementers of clinical prediction models should consider incorporating mechanisms to identify underrepresented patients during deployment, rather than relying solely on aggregate performance measures obtained during development and validation or on approaches intended to improve model generalizability. Several considerations are important for practical implementation. First, there is no universal threshold for defining when a patient is sufficiently different from the development population. The choice of threshold will depend on the clinical context and the desired balance between identifying potentially unreliable predictions and maintaining the usefulness of the model. Second, the characteristics contributing to underrepresentation may differ between patients. Therefore, a deviation score is most useful when accompanied by interpretable information about the characteristics contributing to it, allowing flagged cases to be considered in their clinical context.

Future research should evaluate OOD detection in more diverse patient populations, prediction models, and healthcare settings to better understand its generalizability. Importantly, prospective studies are needed to assess how OOD detection can be integrated into clinical workflows and whether providing this information to clinicians influences their interpretation of predictions, clinical decisions, and ultimately patient outcomes. Further research could also investigate how the characteristics identified through OOD detection can inform model development and updating, for example by guiding the collection of additional data from underrepresented patient groups.

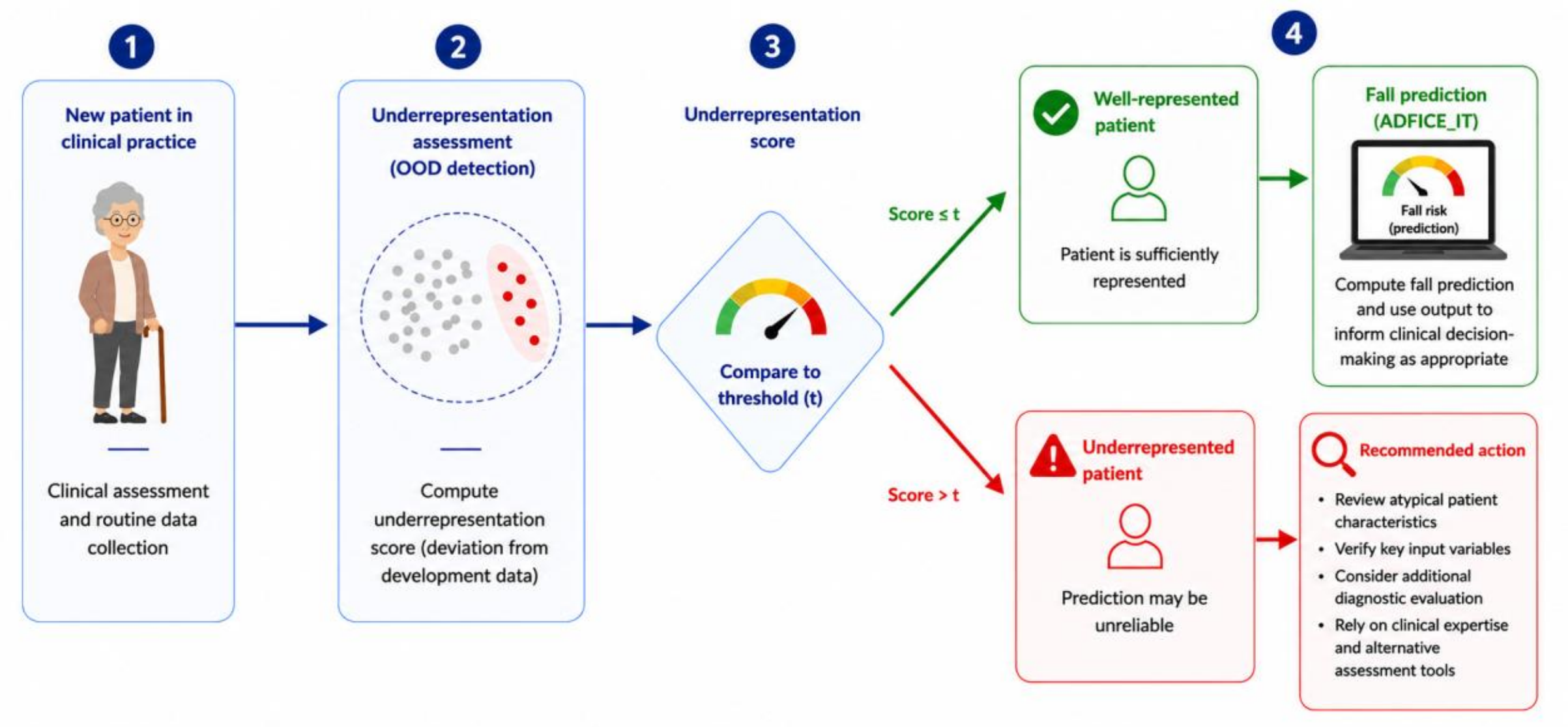

*Figure 3. Schematic illustration of how OOD detection can be integrated into a clinical fall prediction workflow to identify underrepresented patients and flag predictions that may be less reliable.*

## Acknowledgement

In accordance with data usage guidelines, we include the following acknowledgements:

“Alerting on adverse Drug reactions: Falls prevention Improvement through developing a Computerized clinical support system: Effectiveness of Individualized medicaTion withdrawal (ADFICE_IT)” is supported by grants of the Netherlands Organisation for Health Research and Development (ZonMW, GGG) (Grant number; 80-84800-98-17065); Aging & Later Life innovation grant APH) and of the Amsterdams Universiteitsfonds (Grant number 8637; 8040; 7265; 7303).

The Longitudinal Aging Study Amsterdam (LASA) is largely supported by a grant from the Netherlands Ministry of Health, Welfare and Sports, Directorate of Long-Term Care. The data collection in 2012–2013 was financially supported by the Netherlands Organization for Scientific Research (NWO) in the framework of the project “New Cohorts of young old in the 21st century” (File Number 480-10-014).

The initial B-PROOF study has received funding so far by the Netherlands Organization for Health Research and Development (ZonMw, Grant 6130.0031), The Hague; unrestricted grant from NZO (Dutch Dairy Association), Zoetermeer; Orthica, Almere; Netherlands Consortium Healthy Ageing (NCHA) Leiden/Rotterdam; Ministry of Economic Affairs, Agriculture and Innovation (project KB-15-004-003), The Hague; Wageningen University, Wageningen; VUmc, Amsterdam; Erasmus Medical Center, Rotterdam.

The ActiFE-Indicators for Monitoring COPD [Chronic Obstructive Pulmonary Disease] and Asthma–(Activity and Function in the Elderly in Ulm) study was supported by the European Union (No. 2005121), and the Ministry of Science, Baden-Württemberg, and the German Research Foundation (RO2606/14-1, DE2674/1-1).

## Statements and Declarations

**Competing Interests:** The authors declare that they have no known competing financial interests or personal relationships that could have appeared to influence the work reported in this paper.

**Funding sources:** This publication was made possible through funding from the Sector Plan for Medicine and Health Sciences, supported by the Dutch Ministry of Education, Culture and Science (OCW).

**Data availability:** The data used in the present study have previously been used for the development and external validation of the AD*F*ICE_IT models, as described in the publications “Validation of the ADFICE_IT Models for Predicting Falls and Recurrent Falls in Geriatric Outpatients” (van de Loo et al., 2023; DOI: 10.1016/j.jamda.2023.04.021) and “Development of the ADFICE_IT Models for Predicting Falls and Recurrent Falls in Community-Dwelling Older Adults: Pooled Analyses of European Cohorts With Special Attention to Medication” (Van de Loo et al., 2022; DOI: 0.1093/gerona/glac080).

Although the data used for the present analyses have been de-identified, they contain individual-level health and demographic information concerning older adults and therefore cannot be made openly available without appropriate data-governance review. In addition, the data are derived from third-party cohort studies and are subject to the data-sharing agreements, consent provisions, and governance requirements of the contributing cohorts and institutions. Consequently, the research team does not have unrestricted ownership or authority to publicly redistribute the complete individual-level dataset.

Researchers who wish to obtain access to the data should submit a data access/request proposal to the AD*F*ICE_IT study team. Requests are subject to review in accordance with the applicable data-sharing agreements and governance requirements, including assessment of the scientific purpose and whether the proposed use is permitted under the relevant cohort and ethical/legal frameworks. Data access requests may be directed to: AD*F*ICE_IT study team, Amsterdam UMC, Email: adfice-it@amsterdamumc.nl.

The AD*F*ICE_IT data resources are managed in collaboration with the institutions contributing the underlying cohorts. Therefore, access to individual-level data may require additional approval from the relevant data-owning institution(s), depending on the cohort(s) and variables requested.

**Author contributions (CRediT taxonomy):** MA: conceptualization, methodology, software, validation, formal analysis, investigation, writing - original draft; BL: conceptualization, validation, resources, data curation, writing - review & editing; DR: writing - review & editing; DD: writing - review & editing; MEV: writing - review & editing; NMS: conceptualization, validation, writing - review & editing; NV: conceptualization, validation, writing - review & editing; AAH: conceptualization, validation, writing - review & editing, supervision; GC: conceptualization, validation, writing - review & editing, supervision.

# Appendix.

## Appendix A. Data Processing

The AD*F*ICE_IT model was externally validated using two independent cohorts: IMPROveFALL and the Utrecht Cardiovascular Cohorts [19]. In this study, we focused on analyzing underrepresented patient groups within these datasets. To maintain consistency with the original study, we followed the same pre-processing procedures, including data harmonization and the imputation of missing values using multiple imputation by chained equations. Additionally, we employed the same set of predictors as listed in Table S1. Further details are available in the original publications [19, 20].

*Table S1. Predictors used in any-fall prediction model with description. Data are presented as mean±SD, n (%), or median [interquartile range] for the validation and development cohorts.*

| Predictor name | Description | Development (Total: 5722) | Validation (Total: 1125) |
| --- | --- | --- | --- |
| **edu** | Educational status | | |
| **edu mid** | Middle | 509 (8.9) | 291 (29.9) |
| **edu high** | High | 1080 (18.9) | 320 (28.4) |
| **zdepression** | Normalized depressive symptoms score | 0.0±1.0 | 0.0±0.94 |
| **bmi** | BMI | 27.2±4.1 | 29.9±4.7 |
| **zfunlim5** | Number of functional limitations | 1 [0, 2] | 1 [0, 2] |
| **zgrip** | Grip strength (kg) | 31.91±10.93 | 25.1±9.4 |
| **zgait** | Gait speed (m/s) | 0.9±0.3 | 1.0±0.4 |
| **bpsysm** | Systolic blood pressure (mm Hg) | 148.2±19.7 | 150.5±24.4 |
| **faller** | History of 1 or more falls in the previous 12 months | 664 (33.0) | 894 (80.7) |
| **recfaller** | History of 2 or more falls in the previous 12 months | 640 (12.7) | 484 (44.2) |
| **fearfall** | Fear of falling | | |
| **fearfall somewhat** | Somewhat afraid of falling | 1056 (18.5) | 433 (38.5) |
| **fearfall very** | Very afraid of falling | 238 (4.2) | 48 (4.3) |
| **smokeyn** | Current smoker | 634 (11.1) | 136 (12.3) |
| **ca. blocker use** | Use of calcium channel blockers | 699 (12.2) | 213 (19.3) |
| **antiepileptics use** | Use of antiepileptics | 108 (1.9) | 48 (4.3) |
| **Incontinence drugs use** | Use of drugs for urinary frequency and incontinence | 76 (1.3) | 44 (4.0) |

## Appendix B. Measuring Deviation (OOD) Scores

Auto-Encoder is a neural network that encodes data into a low-dimensional representation capturing its essential features, and then reconstructs the original input based on the encoded information. Training Auto-Encoder on a dataset enables model to reconstruct inputs coming from the same distribution to some extent. However, as inputs deviate further from the training distribution, the reconstruction error increases, since the model hasn't learned to extract meaningful features from such OOD data. As a result, reconstruction error of Auto-Encoder, measured as the mean squared error between the original input and its reconstruction, is an effective tool for identifying patients insufficiently represented in the development data. This reconstruction error is also referred to in the literature as “OOD score” or “deviation score”, as it indicates the degree to which an input is OOD, or in other words, deviates from the reference data. Measuring the OOD score for an input involves two steps: 1) Training an Auto-Encoder on the development data, and 2) Calculating the reconstruction error of Auto-Encoder on the target input.

We leveraged this property of Auto-Encoders to identify external data patients who deviate from the development set. Specifically, we trained an Auto-Encoder on the same data used to develop the fall prediction model, with identical characteristics as listed in Table S1. The data were split into training and validation subsets (80/20 split), with the model trained exclusively on the training subset and hyperparameters tuned based on validation performance. The autoencoder had two hidden layers with 100 and 50 neurons, respectively, and a latent space of 20 neurons. It was optimized to minimize reconstruction error (mean squared error) using the Adam optimizer, with a learning rate of 1e-3 and batch size of 128, for 10 epochs with early stopping based on validation loss.

The trained Auto-Encoder was then applied to the external dataset, and reconstruction errors were computed for each patient. These errors served as the OOD score to flag patients whose data deviated from the training distribution. To implement this, we utilized code from a publicly available online repository[1].

We also uncovered the characteristics that contribute most to the OOD score for each patient by measuring the reconstruction error for each characteristic individually [26]. Characteristics with higher reconstruction error are likely those exhibiting values that are less frequently observed in the development data, either on their own or in combination with other factors, thereby increasing the overall OOD score.

## Appendix C. Impact of Deviation Factor on Performance Drop

The underrepresented patients found in the validation cohort do not cover all possible types the model may encounter in practice. To explore how different kinds of underrepresentation can affect fall prediction performance, we intentionally synthesized additional OOD groups. The process of synthesizing the OOD groups involved two steps: 1) identifying the three binary characteristics in the development data that strongly influence the fall prediction outcome, as well as the three with the weakest influence, and 2) generating OOD cases by flipping the values of two out of the three strongly influential characteristics, or two out of the three weakly influential ones. We then evaluated model performance by analyzing the AUC of fall predictions within each of these synthetic OOD groups. Additionally, we checked how well the generated OOD groups could be separated from the original data to ensure they were sufficiently distinct. This was done by measuring how accurately a logistic regression model, known as membership model, could distinguish between the two groups [30].

[1] https://github.com/Pacmed/ehr_ood_detection/blob/master/src/models/autoencoder.py

Results are provided in Table S2. The separability results in this table confirm that all the generated OOD groups are sufficiently distinct from the development data. However, not all of these groups lead to a decrease in fall prediction performance. While OOD groups based on the strongly influential characteristics result in a reduced performance, those based on less influential characteristics maintain the same performance as in the development data. Therefore, the factor(s) that causes a patient to be infrequently observed in the data critically influence the extent of the performance drop.

*Table S2. Any fall prediction performance for the synthesized OOD groups, along with their separability levels from the development data. Each OOD group was created by flipping the values of two predictors within the development data—chosen for their expected strong or minimal influence on fall risk. This table shows that separable data only leads to a drop in performance when the factor causing the separation is not a weak predictor.*

| Flipped Predictors | Strong Predictors? | Fall Prediction AUC | Separability AUC |
| --- | --- | --- | --- |
| Recurrent falls,<br>High edu | ✅ | 0.53 | 0.86 |
| Past fall,<br>Recurrent falls | ✅ | 0.54 | 0.83 |
| High edu,<br>Recurrent falls, | ✅ | 0.53 | 0.86 |
| Incontinence meds,<br>Antiepileptics use | ❌ | 0.65 | 0.99 |
| Incontinence drugs use,<br>Ca blocker use | ❌ | 0.65 | 0.99 |
| Antiepileptics use,<br>Ca blocker use | ❌ | 0.66 | 0.99 |
| None (development data itself) | - | 0.66 | - |

## Appendix D. Underrepresented Patients Threshold

The analysis was conducted under two complementary scenarios: (1) evaluating prediction error across increasing deciles of deviation scores, as shown in Figure 1(c), and (2) comparing the decline in predictive performance between underrepresented groups and the remaining patient population. While the first scenario provides insight into model performance as data increasingly deviate from the development distribution, the second scenario requires a strict threshold on the deviation score to distinguish underrepresented patients.

As noted in the main text, the threshold depends on how strict we are in distinguishing the underrepresented patients. Figure S1 shows the distribution of deviation scores for the validation and development datasets, along with the threshold adopted in our analysis, defined as the 90th percentile of deviation scores in the validation data. The figure indicates that cases with deviation scores above this threshold are meaningfully distinct from the development data distribution.

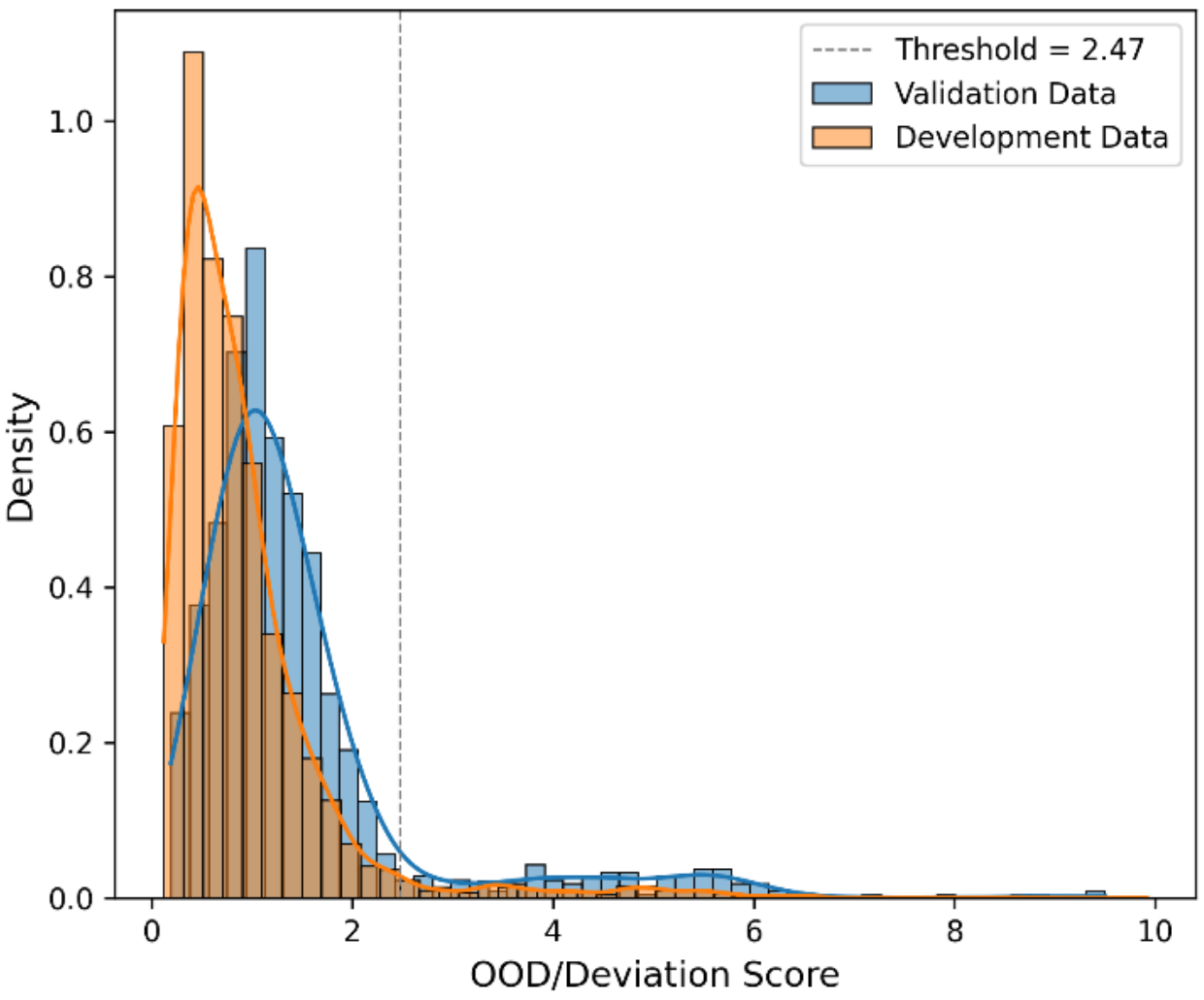

*Figure S1. Histogram of computed OOD (deviation) scores for patients in the development and validation datasets, with the threshold used to identify underrepresented patients highlighted.*

## Appendix E. Calibration Curve Comparisons with the Development Dataset

To further investigate calibration performance across patient groups, we compared the calibration curves of the underrepresented group and the remaining patients with the calibration curve obtained from the development dataset. The calibration curve from the development dataset was derived from the hold-out test set, which was not used during model training and was generated using an 80%/20% train–test split.

Figure S2 shows the calibration curves. Consistent with the results presented in the main paper, miscalibration was observed across all groups. However, the miscalibration appears more pronounced in the underrepresented group within the validation dataset compared with both the remaining patients in the validation dataset and the held-out test split of the development dataset. These findings further support the observation that the model exhibits poorer calibration for the underrepresented group.

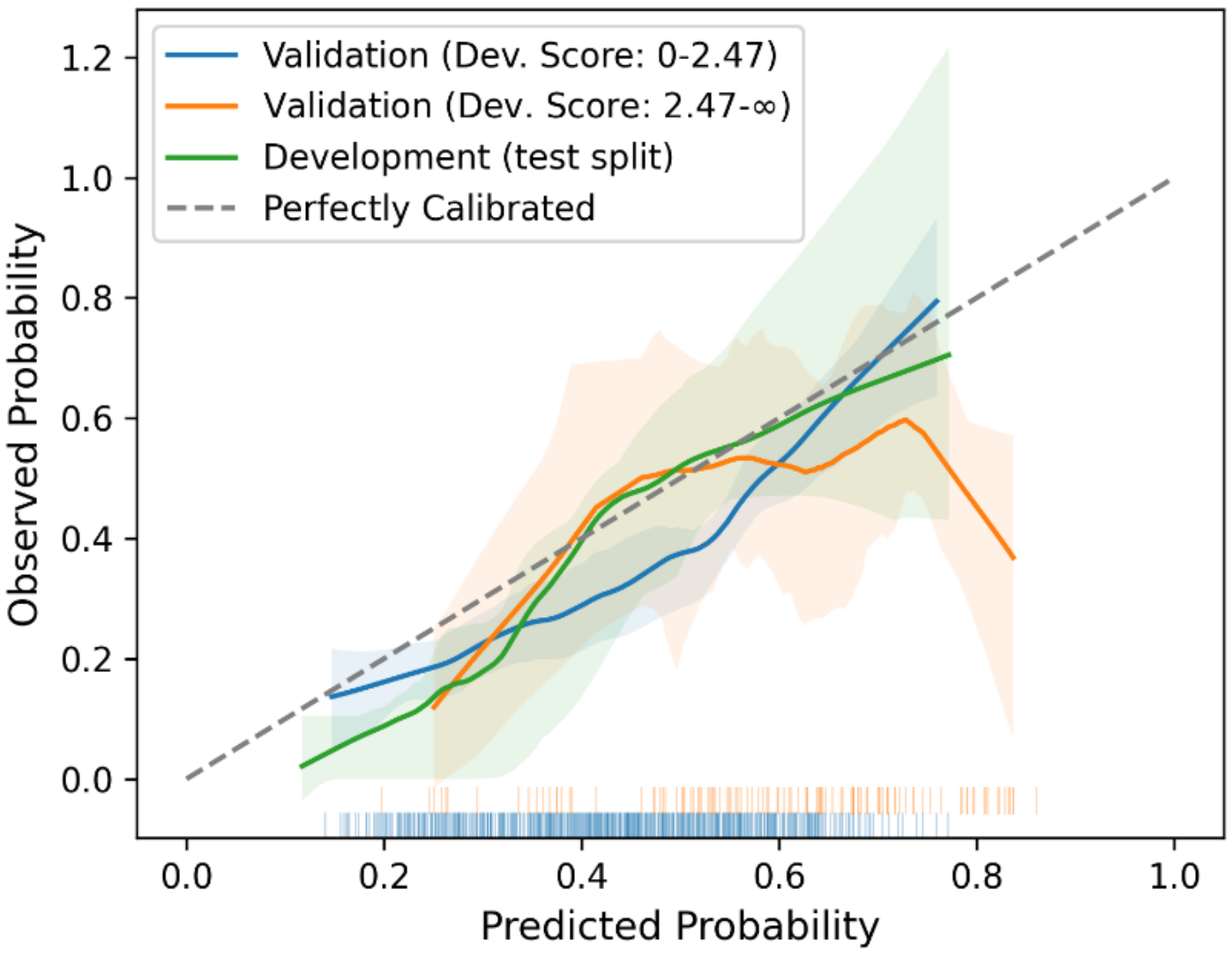

*Figure S2. Comparison of calibration curves for the underrepresented group and the remaining patients in the validation dataset, and for the test split of the development dataset.*

# Appendix F. Impact of Model Calibration

Results presented in the main text showed a miscalibration of fall risk in the validation cohort, with this miscalibration becoming more pronounced among patients with higher deviation scores. A potential solution to this issue could be recalibrating the model on the validation cohort, particularly if the model is intended for deployment at the external site. To explore this, we recalibrated the model using the validation cohort and replotted the results in Figure S3. As expected, recalibration improved overall model calibration on average. However, it did not fully resolve the miscalibration of risk among patients with higher deviation scores. Specifically, plot (b) indicates that notable underestimation and overestimation of fall risk happens in these patients. Underestimation may result in undertreatment and thus avoidable fall incidents, while overestimation may result in overtreatment, increased fear of falling, and maybe unnecessary loss of resources. This suggests that, while model calibration can improve overall performance, challenges with underrepresented patients persist due to inherent data variability.

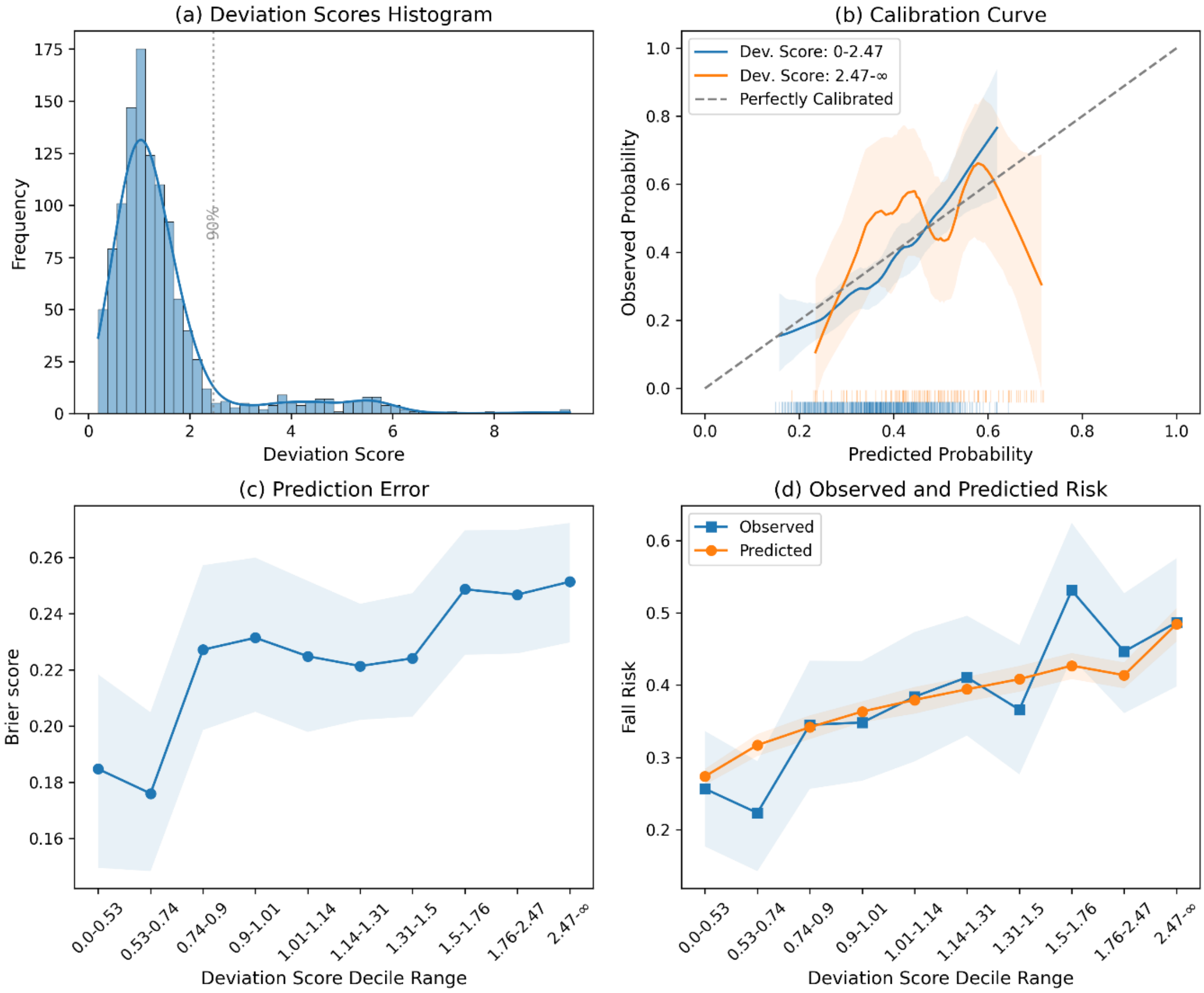

*Figure S3. Impact of model calibration on the results. This plot is the same as Figure 1, with the difference that prediction model is recalibrated in the validation cohort. The histogram of deviation scores indeed remains the same as it is independent of the prediction model.*

## Appendix G. Tabular Summary of Model Performance Across Deviation Deciles

To complement the visualizations presented in Figure 1, Table S4 summarizes the predicted and observed fall risks, along with calculated Brier score, across deciles of deviation scores. This tabular format provides a more granular view of the model’s performance and miscalibration trends.

*Table S3. Predicted and observed fall risks, along with Brier scores, across deciles of deviation scores. This table complements Figure 1.*

| Decile | Deviation Score Range | Observed Fall Risk | Predicted Fall Risk | Prediction Brier Score |
| --- | --- | --- | --- | --- |
| **$0^{th}$ - $10^{th}$** | 0.0 – 0.53 | 0.26 (0.18-0.34) | 0.30 (0.29-0.32) | 0.18 (0.15-0.22) |
| $10^{th}$ - $20^{th}$ | 0.53 – 0.74 | 0.22 (0.15-0.31) | 0.36 (0.34-0.38) | 0.19 (0.16-0.21) |
| $20^{th}$ - $30^{th}$ | 0.74 – 0. 90 | 0.33 (0.25-0.42) | 0.39 (0.38-0.42) | 0.23 (0.21-0.26) |
| $30^{th}$ - $40^{th}$ | 0.90 – 1.01 | 0.35 (0.28-0.44) | 0.42 (0.41-0.45) | 0.24 (0.22-0.27) |
| $40^{th}$ - $50^{th}$ | 1.01 – 1.14 | 0.38 (0.30-0.48) | 0.45 (0.42-0.47) | 0.23 (0.21-0.26) |
| $50^{th}$ - $60^{th}$ | 1.14 – 1.31 | 0.41 (0.32-0.50) | 0.47 (0.44-0.49) | 0.22 (0.20-0.24) |
| $60^{th}$ - $70^{th}$ | 1.31 – 1.50 | 0.37 (0.28-0.45) | 0.49 (0.46-0.51) | 0.24 (0.22-0.26) |
| $70^{th}$ - $80^{th}$ | 1.50 – 1.76 | 0.53 (0.44-0.62) | 0.51 (0.49-0.53) | 0.24 (0.22-0.26) |
| $80^{th}$ - $90^{th}$ | 1.76 – 2.47 | 0.45 (0.37-0.53) | 0.49 (0.47-0.52) | 0.25 (0.23-0.27) |
| $90^{th}$ - $100^{th}$ | 2.47 - ∞ | 0.49 (0.38-0.59) | 0.58 (0.55-0.61) | 0.26 (0.23-0.30) |

## Appendix H. Brier Score and Fall Risk With Different Bins

In Figure 1, we used deciles of the deviation scores for binning, which ensured equal sample sizes across bins. However, this approach resulted in some bins being very close in deviation values, limiting the separation between groups. To address this, we manually defined thresholds to group deviation scores in a way that better distinguishes between levels of deviation. The defined thresholds are: {0, 1, 2, 4, 6, ∞}, resulting in groups with sample sizes of {442, 520, 88, 62, 13}, respectively.

Figure S4 presents the prediction error, measured by the Brier score, as well as fall risk using this manual binning approach. The trend of increasing prediction error with higher deviation scores becomes more apparent in this plot. However, due to smaller sample sizes in the higher OOD bins, the confidence intervals are wider. The discrepancy between predicted and observed fall risks at higher deviation scores is also more clearly visible in this figure.

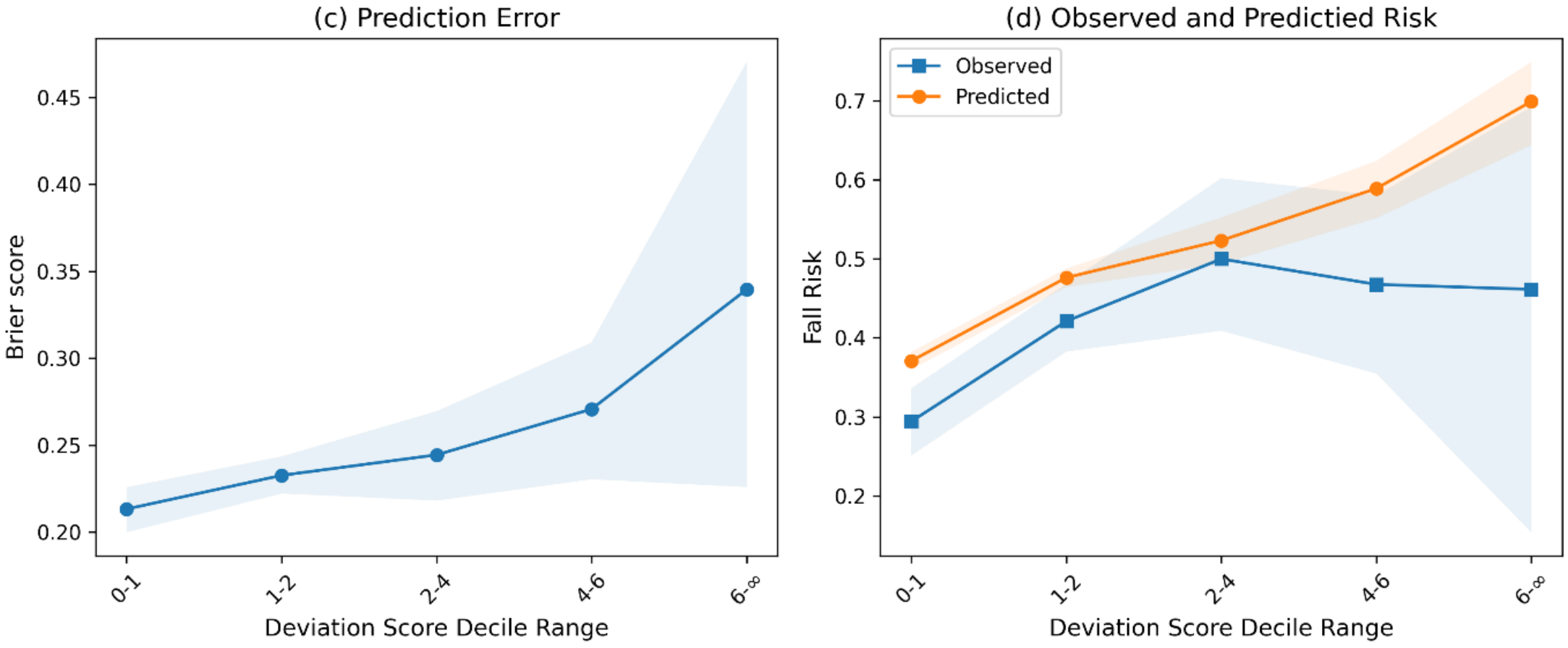

*Figure S4. Predicted and observed fall risks, along with Brier scores, across manually defined deviation score bins. This plot uses custom thresholds to better distinguish levels of patient deviation compared to decile-based binning. Shaded represent 95% confidence intervals estimated via bootstrapping.*

## Appendix I. Recurrent Fall Prediction

The results presented in the main text focused on the prediction of *any* fall. Here, we provide a summary of the main findings for *recurrent* fall prediction. The AUC of recurrent fall prediction in the underrepresented groups with deviation score above 2 was 0.53 and 0.55 in the IMPROveFALL and Utrecht Cardiovascular cohorts, respectively, while it was 0.65 and 0.73 in the rest of the data from these cohorts. Additionally, we present the Brier scores of predictions in Figure S5. As observed in the main text, greater deviations from the development data leads to higher fall prediction errors.

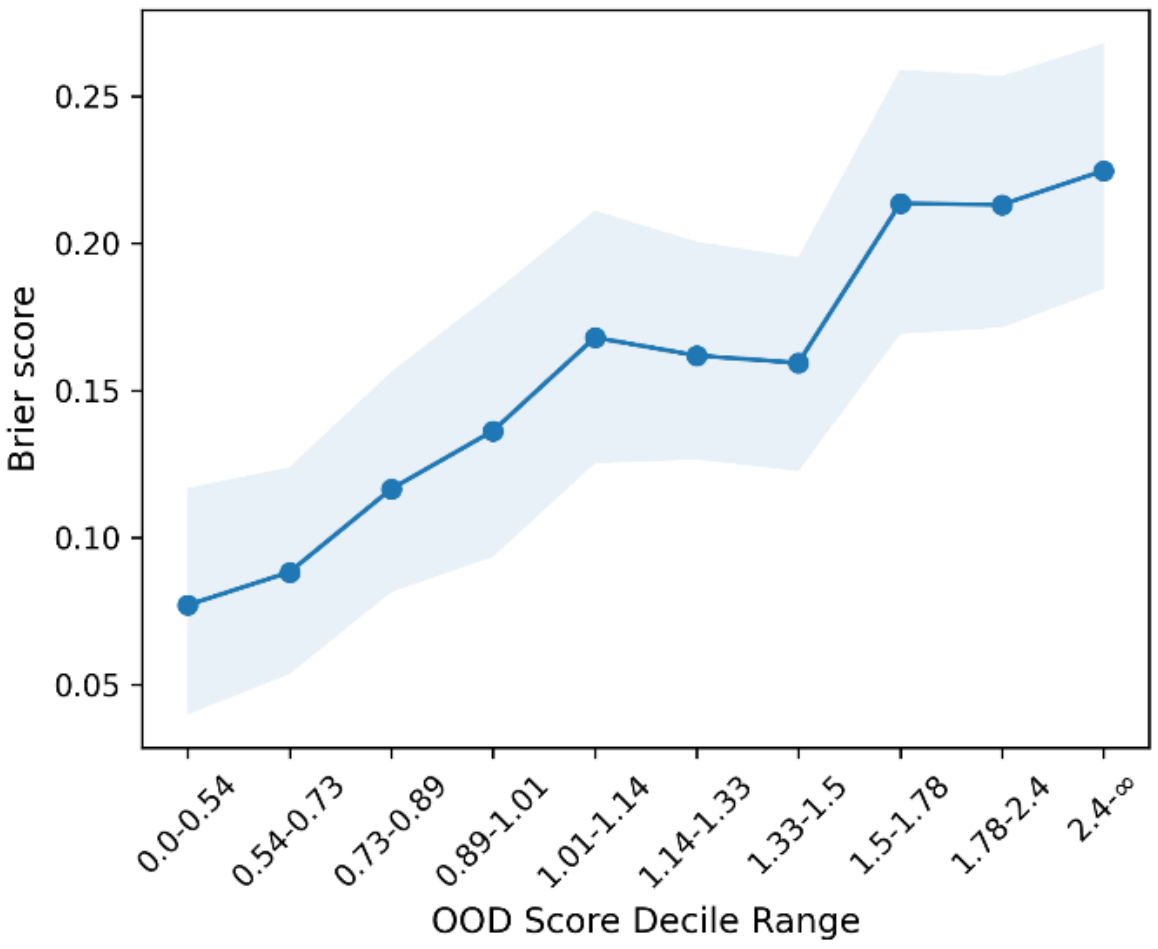

*Figure S5. Brier scores for recurrent fall predictions across the validation cohort, stratified by deciles of OOD/deviation scores. Shaded represent 95% confidence intervals estimated via bootstrapping.*

## Appendix J. Alternative OOD Detection Approaches

As highlighted in the main text, we adopt the autoencoder for deviation (OOD) scoring based on its strong performance in recent benchmarks. To provide a point of comparison, we also evaluate an alternative approach using DeepSVDD. DeepSVDD learns a neural network representation that encloses in-distribution data within a compact hypersphere in latent space, producing higher deviation scores for samples farther from this center. For both methods, we rank samples by their deviation scores and partition them into deciles, from most in-distribution to most out-of-distribution. Within each decile, we compute the model’s prediction error, enabling a comparison of how prediction performance degrades with increasing distributional shift across the two approaches.

Results are illustrated in Figure S6. Both approaches show an increasing trend in prediction error with increasing deviation from the development data. However, the gradient is steeper for the autoencoder, indicating that the outliers it identifies are associated with larger prediction errors. This suggests that the deviation scores produced by the autoencoder are more strongly aligned with prediction-relevant deviations from the training distribution. In other words, samples identified as outliers by the autoencoder tend to correspond to regions of the input space where the predictive model exhibits higher error.

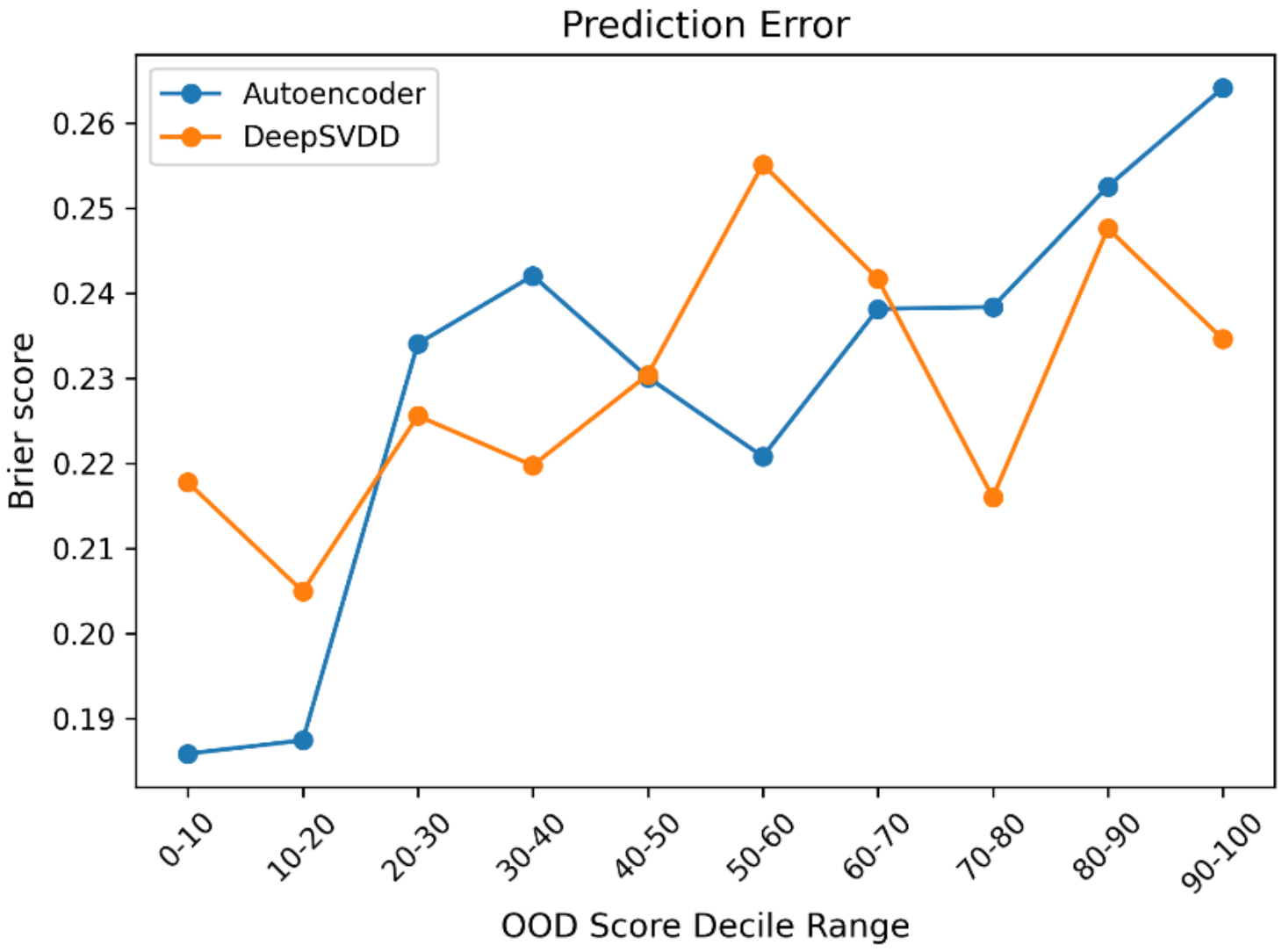

*Figure S6. Comparison of prediction error across deciles of OOD scores for the autoencoder and DeepSVDD. Deciles are ranked from most in-distribution (lowest OOD score) to most out-of-distribution (highest OOD score).*

## Appendix K. Deviation Factors in Patients With Highest Deviation Scores

We examined the characteristics contributing most to elevated deviation scores in the underrepresented group. Across patients, the strongest contributors were characteristics that were rare in the development cohort. For instance, specific binary medication indicators, namely incontinence drug use and antiepileptic use, were relatively rare in the training dataset, occurring in approximately 1% and 2% of patients, respectively; patients with a positive value for these features exhibited substantially higher deviation scores.

Similarly, extreme values of continuous variables contributed to elevated deviation scores. For example, BMI values far outside the development cohort distribution (mean ± SD: 27.2 ± 4.1) were associated with increased deviation. Patients with very low BMI values, well below the typical range observed during training, were flagged as highly OOD.

## Appendix L. Distribution of Patient Characteristics Across Deviation Score Categories

Figure S7 illustrates the distribution of individual patient characteristics across categories of increasing deviation scores. Although the characteristics contributing to deviation varied between patients, several patterns were observed. Patients with higher deviation scores were more likely to use incontinence and antiepileptic medication, while those with greater deviation also tended to have more functional limitations. These findings suggest that, despite the heterogeneous reasons for individual patients' deviation scores, underrepresented patients shared some common clinical characteristics within the validation population.

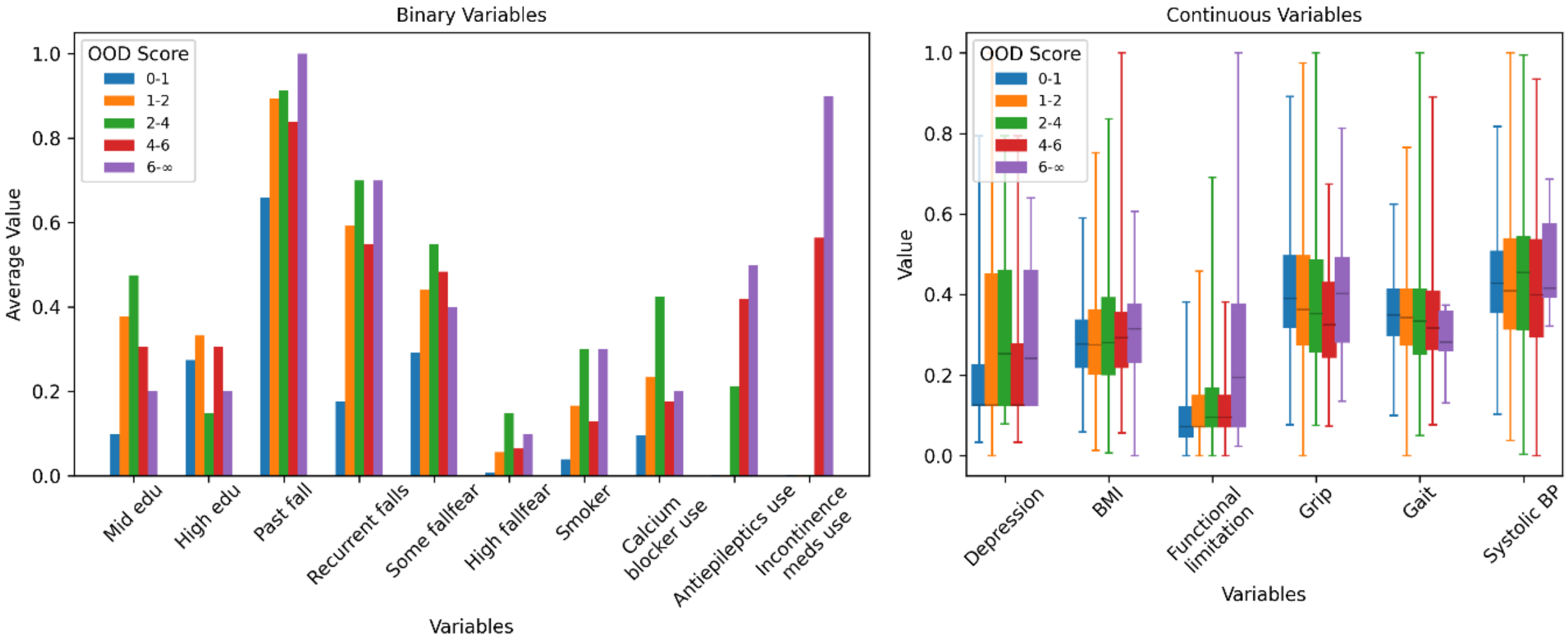

*Figure S7. Distribution of patient characteristic values across increasing categories of deviation scores. For binary variables, values are presented as proportions, while continuous variables are summarized using box plots. Continuous variables are scaled to the range [0, 1] using min–max normalization to facilitate comparison across characteristics.*